\documentclass[10pt,twocolumn,letterpaper]{article}

\usepackage[pagenumbers]{cvpr} %

\usepackage{xcolor}
\usepackage{multirow}
\usepackage{capt-of}  %
\newcommand{\rot}[1]{\rotatebox{90}{#1}} %

\definecolor{darkgray}{gray}{0.5}  %
\newcommand{\dg}[1]{\textcolor{darkgray}{#1}}
\usepackage{colortbl}
\definecolor{teacherbg}{RGB}{221,235,247}  %
\newcommand{\tc}{\cellcolor{teacherbg}}  %
\DeclareRobustCommand{\teacherhl}[1]{{\setlength{\fboxsep}{1pt}\colorbox{teacherbg}{#1}}}  %
\definecolor{otherbg}{gray}{0.88}  %
\newcommand{\oc}{\cellcolor{otherbg}}  %
\DeclareRobustCommand{\otherhl}[1]{{\setlength{\fboxsep}{1pt}\colorbox{otherbg}{#1}}}  %

\makeatletter
\renewcommand\paragraph{\@startsection{paragraph}{4}{\z@}{1ex \@plus .5ex \@minus .2ex}{-1em}{\normalfont\normalsize\bfseries}}
\makeatother

\usepackage{xspace}

\newcommand{\nicetable}{
    \centering
    \small
    \setlength{\tabcolsep}{4pt}
\renewcommand{\arraystretch}{1.2}
    }

\definecolor{cvprblue}{rgb}{0.21,0.49,0.74}
\usepackage[pagebackref,breaklinks,colorlinks,allcolors=cvprblue]{hyperref}

\title{RAPID: How to distill models in-domain (fast)}

\author{%
  Felix B. Mueller$^1$, Jan F.~Meier$^1$, Alexander Ecker$^{1,2}$, Timo Lüddecke$^1$ \vspace{4pt}\\
  $^1$ \footnotesize Institute of Computer Science and Campus Institute Data Science, University Göttingen, Germany\\
  $^2$ \footnotesize Max Planck Institute for Dynamics and Self-Organization, Göttingen, Germany\vspace{4pt}\\
  \footnotesize\texttt{felix.mueller@cs.uni-goettingen.de}
}

\begin{document}
\maketitle

\begin{abstract}
Vision foundation models provide strong general-purpose features, but their size and compute requirements make them impractical for many real-world deployments. At the same time, typical application domains often require only a fraction of the foundation model's capabilities. This mismatch makes in-domain distillation attractive: rather than preserving generality, a foundation model is compressed into a compact specialist for the target domain.
Existing distillation methods, however, are compute-intensive and utilize large generic datasets, making distillation prohibitive for data- and compute-constrained practitioners. 
We present a simple recipe for fast distillation on small data that combines progressive resolution scaling, token dropping, and multi-layer feature distillation. Our approach outperforms state-of-the-art models on ImageNet distillation with 5$\times$ less compute. We show in-domain distillation of a ViT-S from scratch on $7k$ to $197k$ samples to work surprisingly well. It outperforms DINOv2-S and almost matches its DINOv2-B teacher performance on eight in-domain evaluations. Our recipe \emph{RAPID} retains high performance at low compute budgets, generalizes across diverse foundation models (CLIP, C-RADIOv3, DINOv3), and benefits from larger teachers in narrow domains. 
Code and models will be released at \url{https://github.com/ecker-lab/rapid/}.

\end{abstract}

\begin{figure}
    \centering
    \includegraphics[width=1\linewidth]{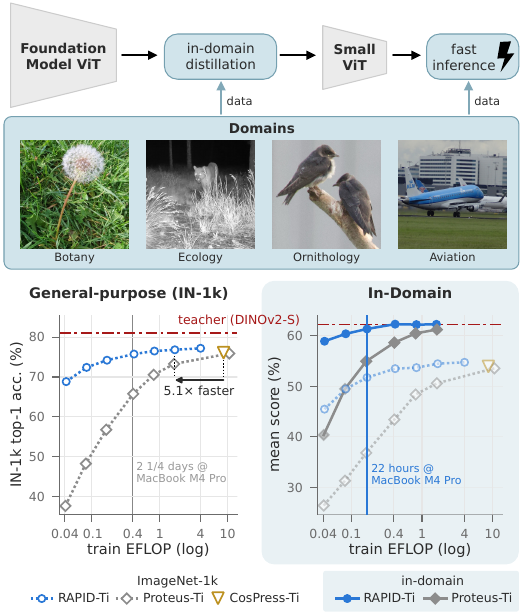}
    \caption{\textbf{Our simple distillation (RAPID) converges much faster than Proteus. In-domain distillation allows students to achieve near-teacher performance.} Distillation from DINOv2-S (22M parameters) to a ViT-Ti (5M) on ImageNet-1k (\emph{Left}) and on four domains evaluated on eight in-domain evaluations (\emph{Right}). Scores are averaged across all evaluations (Botany: PlantDoc, Herbarium (Accuracy). Ecology: iWildCam ID/OOD (macro-F1). Ornithology: NABirds, CUB-200 (Acc). Aviation: Aircraft (Acc), Pascal-Parts-Aircraft (mIoU)). \emph{EFLOP} $= 10^{18}$ FLOP.}
    \label{fig:teaser_mls}
\end{figure}

\section{Introduction}
\label{sec:intro}
Vision foundation models such as CLIP~\cite{radford_learning_2021}, DINOv2~\cite{oquab_dinov2_2024}, and DINOv3~\cite{simeoni_dinov3_2026}, have become the basis for a wide range of downstream applications across diverse domains. Their strong generalization, however, comes from scale: the most capable models contain hundreds of millions to billions of parameters, which makes them impractical whenever latency, memory, or energy are constrained. Model distillation is the standard remedy, as it transfers much of the teacher's capability into a smaller student which has significantly lower inference cost~\cite{hinton_distilling_2015}. 
While early distillation approaches operated only on class logits in the last layer, modern methods also operate on features at various layers~\cite{romero_fitnets_2015,yang_vitkd_2024}.
Modern families of foundation models rely on feature distillation to derive their smaller variants~\cite{oquab_dinov2_2024,simeoni_dinov3_2026,bolya_perception_2025}. 

While large foundation models provide powerful generic features, many domain scientists and applied users need models with strong performance in their narrow domain under tight compute budgets. This is particularly important in inference-heavy use cases.
Such use cases can be addressed by in-domain distillation, which aims to learn only those features required for a given domain and is thus able to retain performance at a stronger compression than general-purpose distillation. 

However, two factors currently impede the adoption of in-domain distillation: data and compute requirements. Recent work showed that access to the original web-scale training data is not necessary for distillation. Proteus~\cite{zhang_accessing_2025} and CosPress~\cite{mannix_preserving_2025} distill foundation models on ImageNet-1K~\cite{deng_imagenet_2009} and recover much of the teacher's performance. However, compute requirements are still a barrier, with conventional wisdom being that model distillation requires long training schedules~\cite{beyer_knowledge_2022}. In this work, we challenge this view on compute. 

Based on the insight that sparsity can dramatically accelerate distillation, we derive a simple recipe: Using the same view for teacher and student, gradually increasing image size, dropping half of the tokens and applying a cosine loss at activations from multiple layers. This way, we obtain better performance than the state-of-the-art CosPress and Proteus models on  general-purpose distillation while using 5$\times$ to $6\times$ less compute. 

Our compute-optimized approach RAPID (Resolution-adaptive progressive in-domain distillation)  is particularly useful for in-domain distillation. Even at modest compute budgets like 0.4 EFLOP ($1$ EFLOP = $10^{18}$ FLOP), we approach teacher performance. Students distilled from scratch exclusively on in-domain data even outperform the official distilled models of the same family which were trained on web-scale data. Surprisingly, we find that domain datasets as small as 7,000 samples suffice to distill on, reducing data requirements. Distillation on ImageNet as an intermediate step, as suggested in prior work~\cite{mannix_preserving_2025}, is not necessary. For compute-constrained practitioners, this makes in-domain distillation practical.
Our method establishes a new Pareto front between training compute and downstream performance on DINOv2 and performs well for various teachers including DINOv3~\cite{simeoni_dinov3_2026}, CLIP~\cite{radford_learning_2021}, and C-RADIOv3~\cite{heinrich_radiov25_2025,nvidia_cradiov3b_2025}, 
In summary, the following contributions establish in-domain distillation as a tool for obtaining powerful yet efficient domain-specific models fast:

\begin{itemize}
    \item The simple distillation recipe RAPID that converges faster and outperforms prior work on ImageNet distillation.
    \item Showing that in-domain distillation nearly matches $4\times$ larger teachers  and outperforms same-size models distilled on web-scale data.
    \item Finding that distillation from scratch is competitive, reducing required distillation data by $7\times$ to $193\times$ in our example domains, compared to continual distillation.
\end{itemize}

\section{Related Work}
\label{sec:related}

\paragraph{Vision foundation models.}
In natural language processing, large-scale self-supervised pretraining has established a single task-agnostic model as the starting point for nearly any downstream application~\cite{devlin_bert_2019, brown_language_2020}. 
Computer vision has followed the same path, with pretraining on large uncurated or weakly labelled data replacing supervised pretraining on ImageNet. Language-supervised models align images with captions to obtain transferable global embeddings~\cite{radford_learning_2021,zhai_sigmoid_2023,tschannen_siglip_2025}, while self-supervised methods either reconstruct masked content~\cite{he_masked_2022,assran_selfsupervised_2023} or perform self-distillation across augmented views~\cite{caron_emerging_2021,zhou_image_2022}.
Scaling self-distillation on curated data, DINOv2~\cite{oquab_dinov2_2024} produces frozen features that perform strongly on both image- and pixel-level tasks, and DINOv3~\cite{simeoni_dinov3_2026} extends this to 7B parameters while keeping dense features stable over long training. Models trained with different objectives excel at different tasks. Agglomerative models therefore use multi-teacher distillation to combine their strengths into a single student~\cite{ranzinger_amradio_2024,heinrich_radiov25_2025,sariyildiz_dune_2025,chaybouti_siglino_2026}.

\paragraph{Model distillation.}
Distillation methods differ mainly in the signal the student imitates. \emph{Logit-based} knowledge distillation matches the softened class probabilities of a teacher head~\cite{hinton_distilling_2015}. Follow-up work modified how logits are transferred~\cite{touvron_training_2021,zhao_decoupled_2022}, studied the teacher--student capacity gap~\cite{cho_efficacy_2019}, and showed that distillation works best as function matching on identical, strongly augmented views over long schedules~\cite{beyer_knowledge_2022}. MaskedKD~\cite{son_role_2025} reduces the teacher’s cost by masking its input tokens, guided by the student’s attention, while the student processes the full image. Since logits are tied to a fixed label space, the student inherits a task-specific representation.
\emph{Logit- and feature-based} methods add auxiliary losses on intermediate activations, \eg, regressing features~\cite{romero_fitnets_2015,heo_comprehensive_2019}, contrasting representations~\cite{tian_contrastive_2020}, or layer-specific objectives for ViTs~\cite{yang_vitkd_2024}, but remain tied to supervised training.

\emph{Purely feature-based} distillation trains the student to reproduce the teacher's representations rather than its predictions. DINOv2 and DINOv3 train their small variants with their self-supervised objective against a frozen large teacher~\cite{oquab_dinov2_2024,simeoni_dinov3_2026}, while agglomerative models regress the features of several teachers through per-teacher heads~\cite{ranzinger_amradio_2024,sariyildiz_unic_2025}. DMAE~\cite{bai_masked_2023} adds feature distillation to MAE pretraining, so that the student encodes only the visible patches, but relies on an MAE teacher and supervised fine-tuning.

Proteus~\cite{zhang_accessing_2025} showed that a foundation model can be distilled into a student using ImageNet-1k alone, by discarding the logit-based components that bias the student towards the ImageNet label space and instead combining token-, patch-, and feature-level objectives. 
CosPress~\cite{mannix_preserving_2025} improved robustness by preserving cosine similarities in the latent space.
Although both approaches reduce the required data by orders of magnitude compared to DINOv3, they still depend on a generic, comparatively large distillation dataset and the long training schedules that come with it.

\paragraph{Task distillation.}
Other works distill foundation models into small models for a specific target task. \citet{vemulapalli_knowledge_2024} adapt the teacher to a labeled task before distilling its predictions, and find that the task's own unlabeled images are usually a better transfer set than generic web data. \citet{marrie_good_2024} show that a probed teacher often suffices and distill it into students initialized from a distilled DINOv2 model, and \citet{borup_distilling_2023} distill several source models selected by task similarity. These approaches rely on labels or pretrained students and only optimize for one specific task, whereas we distill task-agnostic students from scratch on unlabeled in-domain images.

\section{The fast distillation recipe (RAPID)}
\label{sec:method}

\begin{figure}
    \centering
    \includegraphics[width=1\linewidth]{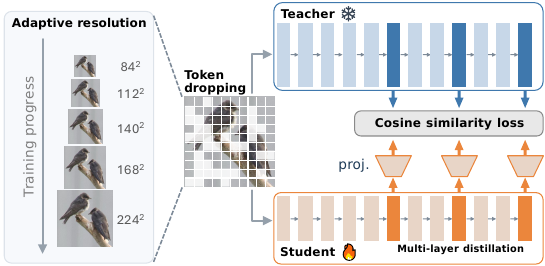}
    \caption{\textbf{Our distillation recipe (RAPID).} We distill a frozen teacher into a student using learned projections and cosine loss on patch and CLS token. We reduce compute by applying token dropping and adaptive resolution scaling to both teacher and student.}
    \label{fig:method}
\end{figure}

In this work, we focus on purely feature-based distillation, where a frozen teacher $T$ is distilled into a student $S$ on unlabeled images without any task-specific heads. Our goal is to distill a Vision Transformer teacher into a smaller student from scratch and to achieve good performance on diverse downstream tasks while training as compute-efficiently as possible. In this section, we first summarize the objectives of Proteus and CosPress (\cref{sec:prelim}) to clarify which components are essential and which can be removed without sacrificing performance.
We then build our recipe by simplifying and modifying their approaches (\cref{sec:recipe}): a cosine feature loss on several layers with progressive resolution scaling and token dropping.
\Cref{fig:method} gives an overview of our recipe.

\subsection{Preliminaries}
\label{sec:prelim}

\paragraph{Notation.}
An image is split into $N$ patches.
For layer $l$, $t_l = (t_l^{\text{cls}}, t_l^{1}, \dots, t_l^{N})$ denotes the CLS and patch tokens of the teacher and $s_l$ those of the student.
Indices $L_S, L_T$ denote the last layers of student and teacher. 
Teacher tokens have dimension $D_T$ and student tokens $D_S < D_T$. $\lVert\cdot\rVert$ denotes the L2 norm, while $d_{\sphericalangle} = 1 - (a^\top b)/(\lVert a\rVert\,\lVert b\rVert)$
denotes the cosine distance.

\paragraph{Proteus.}
Proteus~\cite{zhang_accessing_2025} predicts the last layer of the teacher with three linear projection heads $h_\text{token}, h_\text{feat}, h_\text{patch}\colon \mathbb{R}^{D_S}\to\mathbb{R}^{D_T}$. $h_\text{token}$ and $h_\text{feat}$ are matching CLS and patch tokens, while $h_\text{patch}$ is a masked-image-modeling objective. Formally, its loss is
\begin{align}
\mathcal{L}_\text{Proteus} =\; & \big\lVert h_\text{token}(s_{L}^\text{cls}) - t_{L}^\text{cls}\big\rVert^2 \nonumber\\
 & + \tfrac{1}{N}\textstyle\sum_{i=1}^{N} \big\lVert h_\text{feat}(s_{L}^{i}) - t_{L}^{i} \big\rVert^2 \nonumber\\
 & + \tfrac{1}{|M|}\textstyle\sum_{i\in M} \big\lVert h_\text{patch}(\tilde s_{L}^{i}) - t_{L}^{i} \big\rVert^2 .
\label{eq:proteus}
\end{align}

For the masked-image-modeling objective, Proteus runs half of each batch through the student $S$ again, with 50\% of patches masked. The masked patches are denoted $\tilde s_{L}^{i}$, where $i \in M$, and $M \subseteq {1, \dots, N}$ is the set of indices corresponding to the masked patches. The head $h_{\text{patch}}$ predicts the teacher’s corresponding tokens $ t_{L}^{i} $ at these locations.

\paragraph{CosPress.}
CosPress~\cite{mannix_preserving_2025} learns a compression mapping $g\colon \mathbb{R}^{D_T}\to\mathbb{R}^{D_S}$ that projects the teacher's tokens to the student's dimension while preserving their cosine similarities. The mapping $g$ is trained only on teacher tokens to minimize the KL divergence between the distribution of cosine similarities before and after compression. The student directly predicts the compressed tokens, $g(t_{L})$, with a cosine loss $d_{\sphericalangle}$ on both the CLS and patch tokens.

\subsection{Simple and efficient feature distillation}
\label{sec:recipe}

As we show below, neither Proteus' masked-image modeling nor CosPress' token compression are needed for feature distillation. We find that combining multi-layer distillation, progressive resolution scaling, and token dropping achieves state-of-the-art performance while considerably increasing distillation speed.

\paragraph{Progressive resolution scaling and token dropping.}
The cost of self-attention grows quadratically with the number of tokens, and the number of tokens grows quadratically with the resolution. Lowering the resolution therefore reduces compute substantially. 
Evidence from supervised training suggests that networks first learn simple, low-order statistics of the data \cite{belrose_neural_2024}, and that early training is dominated by low-frequency image content \cite{wang_efficienttrain_2023}. We hypothesize that the same holds for distillation: early in training, the student mainly learns coarse features that do not require full resolution. We therefore start distillation at a low resolution and increase it in steps. This is inspired by progressive resizing in supervised and weakly-supervised training~\cite{bolya_perception_2025,tan_efficientnetv2_2021}, but with a more aggressive schedule. For patch size 14, we distill at 84, 112, 140, 168 and 224\,px, \ie, at 36 to 256 patches per image.

Following the same reasoning, we also introduce token dropping during training: We keep a random 50\,\% of the patch tokens of each image and discard the rest, i.\,e. both the student and the teacher process only half of the tokens. For a DINOv2 ViT-S teacher and a ViT-Ti student, resolution scaling reduces the mean cost of a base step from 23.1 to 9.8\,GFLOP per image, and token dropping further to 4.7\,GFLOP. Teacher and student always see the same tokens, \ie with the same resolution scaling, token dropping, and augmentation applied, following the idea that we want to learn an exact function matching between teacher and student~\cite{beyer_knowledge_2022}. Positional embeddings are interpolated. We disable token dropping towards the end of training to match what the model sees during inference.

\paragraph{Multi-layer distillation.}
A loss on the last layer reaches the early layers of the student only through backpropagation through the whole network. To give early layers a stronger training signal, we calculate a loss on intermediate layers. Let $\mathcal{B}$ be the set of pairs $(l, k)$ of a distilled student layer $l$ and a corresponding teacher layer $k$, the total loss is
\begin{equation}
\mathcal{L} = \sum_{(l,k)\in\mathcal{B}} \lambda_{l,k} \frac{\lVert \nabla' \ell_{L_S,L_T}  \rVert_F}{\lVert \nabla' l_{l,k} \rVert_F} \ell_{l,k} .
\label{eq:loss}
\end{equation}
$\lambda_{l,k}$ controls the weighting between the layers and is decayed towards final-layer-only supervision during training. We observe that the relative magnitude of gradients between intermediate layers and final layers shifts during training. To balance the contribution of different layers and to ensure that the final layer is weighted higher than intermediate layers, we normalize loss terms by their relative gradient magnitude~\cite{chen_gradnorm_2018}. The Frobenius norm $\lVert \nabla' l_{l,k} \rVert_F$ is calculated using a stop-gradient after $h_{l}$ and the layer norm and before block $l$ of the student. It is measured every 1,000 steps.

\paragraph{Cosine feature loss.}
We predict the teacher's tokens and score each token by its cosine distance $d_{\sphericalangle}$.
A linear projection head $h_l$ maps the student’s output at layer $l$ to the teacher’s dimension. We extract $s_l, t_k$ after transformer blocks $l$ and $k$ and normalize by either the final LayerNorm ($l=L$) or next-layer pre-norm ($l<L$) of student and teacher respectively.
For student layer $l$ and teacher layer $k$, CLS and patch tokens contribute equally to the loss:
\begin{equation}
\ell_{l,k} = d_{\sphericalangle}\big(h_{l}(s_l^\text{cls}), t_k^\text{cls}\big) + \frac{1}{|K|}\sum_{i\in K} d_{\sphericalangle}\big(h_{l}(s_l^{i}), t_k^{i}\big),
\label{eq:layer_loss}
\end{equation}
where $K$ is the set of patch token indices.

\section{Experiments}
\label{sec:experiments}

\paragraph{General-purpose distillation.}
We use ImageNet-1k as general-purpose distillation dataset. Following \citet{kornblith_better_2019} and \citet{ericsson_how_2021}, we also evaluate on FGVC Aircraft~\cite{maji_finegrained_2013}, Caltech-101~\cite{fei-fei_learning_2004}, Stanford Cars~\cite{krause_3d_2013}, CIFAR-10/100~\cite{krizhevsky_learning_2009}, Describable Textures (DTD)~\cite{cimpoi_describing_2014}, Oxford 102 Flowers~\cite{nilsback_automated_2008}, Food 101~\cite{bossard_food101mining_2014}, Oxford Pets~\cite{parkhi_cats_2012}, SUN397~\cite{xiao_sun_2010} and VOC2007~\cite{everingham_pascal_2010}, and additionally include CUB-200~\cite{wah_caltechucsd_2011} to test finegrained classification. Lastly, we evaluate local feature quality on semantic segmentation on Pascal VOC \cite{everingham_pascal_2010} and ADE20k \cite{zhou_semantic_2019}.

\begin{figure}
    \centering
    \includegraphics[width=0.9\linewidth]{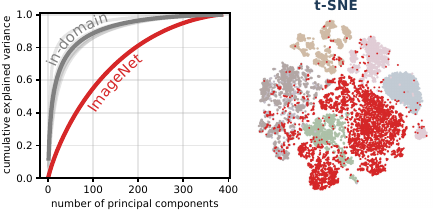}
    \caption{\textbf{In-domain datasets require only a small subspace of foundation model features.} \emph{Left.} Explained variance vs. PCA dimensions of DINOv2-S features for ImageNet-1k (red) and in-domain datasets. \emph{Right.} t-SNE plot of the same features.}
    \label{fig:pca}
\end{figure}

\paragraph{In-domain distillation.}
We hypothesize that a small student can retain most of its large teacher's capabilities when focusing on a single domain. To motivate this, we consider the explained variance over PCA dimensions and the distribution of features, both in DINOv2 embedding space (\cref{fig:pca}). In-domain datasets (gray) are more localized in the embedding space and saturate explained variance earlier that ImageNet. Distilling into a small student should thus preserve more information about a domain than ImageNet distillation can.

To test this hypothesis, we use four exemplar domains: \textbf{botany}, \textbf{ornithology}, \textbf{ecology} and \textbf{aviation}. We evaluate on PlantDoc~\cite{singh_plantdoc_2020} and Herbarium~\cite{tan_herbarium_2019} for \textbf{botany}, NABirds~\cite{vanhorn_building_2015} and CUB-200~\cite{wah_caltechucsd_2011} for \textbf{ornithology}, iWildCam~\cite{beery_iwildcam_2021,koh_wilds_2021} in-domain and out-of-domain split for \textbf{ecology}, and FGVC Aircraft~\cite{maji_finegrained_2013} and a aircraft-only subset of Pascal-Parts~\cite{chen_detect_2014} segmentation for \textbf{aviation}. For ornithology, ecology, and aviation, we simply distill on one dataset from the domain (NABirds train, 24k images; iWildCam train, 130k; Aircraft train+val, 7k) and evaluate that model on all in-domain tasks. For botany, we combine PlantDoc, Herbarium and web-sourced plant images into a 197k images distillation dataset to bridge the distribution gap between PlantDoc (field images) and Herbarium (pressed herbarium sheets).

\paragraph{Model training.}
As our main goal is to obtain small backbones, we focus on ViT-Ti and ViT-S students with ViT-S and ViT-B teachers. Students are initialized randomly. For comparability with Proteus and CosPress, we run our experiments on DINOv2~\cite{oquab_dinov2_2024} without registers.
Our training spends 23.3, 23.3, 5.8, 17.4 and 30.2\,\% of its steps at 84, 112, 140, 168 and 224\,px. We use uniform 50\,\% token dropping and disable it for the last 13\,\% of all steps. For 12-layer ViTs, we distill student and teacher layers 5, 8 and 11 with $\lambda_{5,5} = \lambda_{8,8} = 0.25$ and $\lambda_{11,11} = 0.5$ (\cref{eq:loss}).
These weights stay fixed for the first 23.3\,\% of all steps, then decay linearly to $(0, 0, 1)$ until 69.8\,\% (beginning of full-resolution training), and stay there.

\paragraph{Baselines.}
We compare our method to two purely feature-based distillation methods (Proteus and CosPress). 
To additionally incorporate logit-based knowledge distillation on equal footing, we compare to the recipe of~\citet{beyer_knowledge_2022} and follow their settings regarding loss, augmentations, and consistent views to distill DINOv2-S$\rightarrow$Ti through an ImageNet-trained classification head (\emph{Logit KD}).
We distill Logit KD for 300 epochs on ImageNet-1k, following CosPress, Proteus, and DeiT~\cite{touvron_training_2021}. We also compare to DINOv2's distillation recipe, DeiT, and EVA-02~\cite{fang_eva02_2024}, but those methods differ in their choice of teacher and distillation data and are thus not directly comparable. %

\paragraph{Evaluation protocol.}
We evaluate the models at a resolution of 224$\times$224 (C-RADIOv3, DINOv3: 256), except for ADE20k, which is evaluated with a 512$\times$512 sliding window following \citet{zhang_accessing_2025}.
We evaluate frozen features with linear probes, because -- unlike prior work focusing on task-specific distillation~\cite{vemulapalli_knowledge_2024} -- our goal is to distill backbones that produce high-quality features that are usable for several tasks in a domain. We follow Proteus' linear probe training protocol, using LBFGS~\cite{liu_limited_1989} to fit probes for all datasets except for ImageNet-1k and ADE20k where SGD and AdamW~\cite{loshchilov_decoupled_2019} are used. We introduce feature normalization for IN-1k and ADE20k, as multi-layer probes are sensitive to varying feature magnitudes across layers, which can degrade performance. We add learning rate and weight decay sweeping for ADE20k, consistent with other probes. For segmentation, we predict segmentation logits at patch level and then upsample using bilinear interpolation. Segmentation tasks (Pascal VOC, ADE20k, Pascal-Parts-Aircraft) use mIoU over all classes including background. iWildCam uses macro-F1. VOC07 uses macro mAP. All other evaluations use top-1 accuracy. We also measure the distillation compute of each run in Exa-FLOPs ($10^{18}$ FLOPs).

\section{Results}
\label{sec:results}

\begin{table*}
\nicetable
\footnotesize
    \centering
    \caption{\textbf{In-domain distillation almost matches \teacherhl{teacher} performance, outperforming same-size general-purpose distillation.} We evaluate both general-purpose and in-domain distilled models on in-domain tasks. \emph{in-domain} are obtained by fitting seperate models for Botany, Ornithology, Ecology and Aircraft. We mainly use DINOv2-B/S as teachers, but some baselines are distilled from \otherhl{other teachers}: DINOv2-S from DINOv2-g, DeiT from a RegNetY-16GF~\cite{radosavovic_designing_2020}, EVA-02 from EVA-CLIP-g/14. Best results among DINOv2-distilled models are bold. \emph{PascPartsA:} aircraft-only subset of Pascal-Parts. \emph{Metrics.} iWildCam (iWC): macro-F1, PascPartsA: mIoU, Rest: accuracy.}
    \vspace{-1ex}
    \begin{tabular}{crrrrrrrlllll}
    \toprule
         & & \multirow{2}{*}{Distillation Data} & \multirow{2}{*}{EFLOP} & \multicolumn{2}{c}{Botany} & \multicolumn{2}{c}{Ornithology} & \multicolumn{2}{c}{Ecology (iWC)} & \multicolumn{2}{c}{Aviation} & \multirow{2}{*}{\shortstack{Mean \\ In-dom.}}\\
         \cmidrule(lr){5-6}\cmidrule(lr){7-8}\cmidrule(lr){9-10}\cmidrule(lr){11-12}
         & & & & PlantDoc & Herbarium & NABirds & CUB & ID & OOD & Aircraft & PascPartsA &  \\
        \midrule
 \multirow{9}{*}{\rot{ViT-S$\rightarrow$Ti}} & \tc DINOv2-S & \tc LVD-142M \dg{142M} & \tc  & \tc 70.3 & \tc 60.4 & \tc 81.6 & \tc 86.1 & \tc 48.1 & \tc 35.0 & \tc 70.4 & \tc 46.0 & \tc 62.2\\
  & \oc DeiT-Ti & \oc ImageNet-1k \dg{1.3M} & \oc  & \oc 53.0 & \oc 41.1 & \oc 62.2 & \oc 73.6 & \oc 38.1 & \oc 22.4 & \oc 46.7 & \oc 34.7 & \oc 46.5\\
  & \oc EVA-02-Ti & \oc ImageNet-22k \dg{14M} & \oc  & \oc 62.7 & \oc 41.9 & \oc 59.8 & \oc 72.2 & \oc 31.1 & \oc 18.8 & \oc 34.1 & \oc 32.1 & \oc 44.1\\
  & CosPress-Ti & ImageNet-1k \dg{1.3M} & 8.7 & 64.4 & 49.7 & 72.2 & 80.7 & 44.6 & 26.9 & 54.3 & 41.0 & 54.2\\
  & Logit KD Ti & ImageNet-1k \dg{1.3M} & 8.6 & 54.7 & 40.5 & 67.2 & 76.9 & 41.4 & 27.2 & 51.8 & 32.9 & 49.1\\
  & Proteus-Ti & ImageNet-1k \dg{1.3M} & 10.6 & 64.0 & 48.5 & 70.2 & 80.2 & 43.7 & 29.1 & 52.8 & 40.0 & 53.6\\

  & Proteus-Ti & in-domain \dg{7k -- 197k} & 4 $\times$ 0.8 & \underline{67.8} & \underline{60.0} & \underline{77.4} & \underline{84.1} & \textbf{47.8} & 29.5 & \underline{70.6} & \underline{46.6} & \underline{60.5}\\
 \cmidrule{2-13}
  & RAPID-Ti (Ours) & ImageNet-1k \dg{1.3M} & 1.7 & 61.4 & 48.5 & 73.0 & 81.7 & 43.5 & \underline{29.9} & 56.8 & 41.0 & 54.5\\
  & RAPID-Ti (Ours) & in-domain \dg{7k -- 197k} & 4 $\times$ 0.4 & \textbf{72.5} & \textbf{61.9} & \textbf{79.0} & \textbf{84.9} & \underline{47.7} & \textbf{33.3} & \textbf{72.1} & \textbf{47.1} & \textbf{62.3}\\
 \midrule
 \midrule
 \multirow{8}{*}{\rot{ViT-B$\rightarrow$S}} & \tc DINOv2-B & \tc LVD-142M \dg{142M} & \tc  & \tc 75.8 & \tc 66.8 & \tc 85.8 & \tc 88.3 & \tc 52.2 & \tc 41.5 & \tc 77.2 & \tc 48.9 & \tc 67.1\\
  & \oc DINOv2-S & \oc LVD-142M \dg{142M} & \oc & \oc 70.3 & \oc 60.4 & \oc 81.6 & \oc 86.1 & \oc 48.1 & \oc 35.0 & \oc 70.4 & \oc 46.0 & \oc 62.2\\
  & \oc DeiT-S & \oc ImageNet-1k \dg{1.3M} & \oc  & \oc 60.2 & \oc 48.3 & \oc 69.4 & \oc 78.4 & \oc 45.6 & \oc 27.8 & \oc 55.0 & \oc 37.0 & \oc 52.7\\
  & \oc EVA-02-S & \oc ImageNet-22k \dg{14M} & \oc  & \oc 65.3 & \oc 51.7 & \oc 67.9 & \oc 77.3 & \oc 39.6 & \oc 24.7 & \oc 48.9 & \oc 36.3 & \oc 51.5\\
  & Logit KD S & ImageNet-1k \dg{1.3M} & 31.9 & 64.0 & 48.3 & 76.2 & 83.9 & 45.5 & 29.2 & 59.6 & 35.9 & 55.3\\
  & Proteus-S & ImageNet-1k \dg{1.3M} & 39.1 & 66.1 & \underline{55.5} & 78.2 & 83.2 & \underline{51.9} & 34.7 & 61.8 & \underline{44.1} & 59.4\\

 \cmidrule{2-13}
  & RAPID-S (Ours) & ImageNet-1k \dg{1.3M} & 8.0 & \underline{67.8} & 55.0 & \underline{79.2} & \underline{84.5} & 51.2 & \underline{34.8} & \underline{64.6} & 43.4 & \underline{60.1}\\
  & RAPID-S (Ours) & in-domain \dg{7k -- 197k} & 4 $\times$ 1.6 & \textbf{75.4} & \textbf{68.0} & \textbf{84.0} & \textbf{86.2} & \textbf{55.0} & \textbf{37.6} & \textbf{77.8} & \textbf{49.8} & \textbf{66.7}\\
 \bottomrule
    \end{tabular}
    
    \label{tab:main_results_mls}
\end{table*}

\begin{figure}
    \centering
    \includegraphics[width=\linewidth]{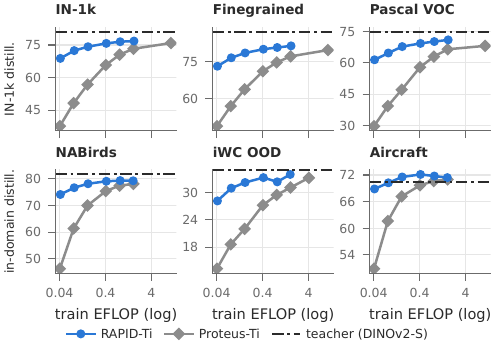}
    \vspace{-4ex}
    \caption{\textbf{RAPID converges faster than Proteus on every benchmark.} Score vs.\ training compute of DINOv2-S$\rightarrow$Ti distillation. \emph{Top:} distilled on ImageNet-1k. \emph{Bottom:} distilled on the target domain.}
    \label{fig:compute_grid_mls}
\end{figure}

\subsection{In-domain distillation}
\label{sec:results-in-domain-distillation}

\paragraph{In-domain distillation outperforms general-purpose distillation.}
We find that on deployment-friendly small models, ViT-Ti (5M parameters) and ViT-S (22M), in-domain distillation clearly outperforms general-purpose distillation, with significantly less data and compute. It almost matches the performance of the $4\times$ larger teacher models.
More concretely, on ViT-S, our approach has an average in-domain performance of 66.7~(\cref{tab:main_results_mls}), outperforming DINOv2-S (62.2), which was distilled on web-scale data and nearly matches the DINOv2-B teacher performance (67.1). We see similar results on RAPID-Ti, which also matches its ViT-S teacher (62.3 vs 62.2, \cref{tab:main_results_mls}). 

\begin{figure}
    \centering
    \includegraphics[width=\linewidth]{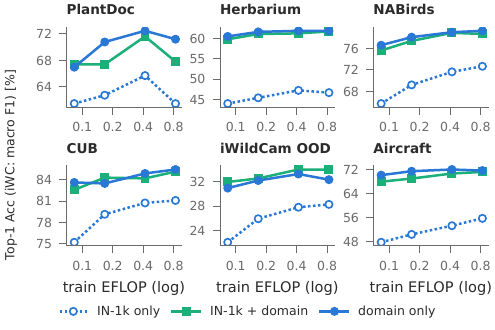}
    \vspace{-4ex}
    \caption{\textbf{In-domain-only distillation  performs on par with continual distillation} despite the distillation dataset being between $7\times$ and $193\times$ smaller. We compare DINOv2-S$\rightarrow$Ti distillation on ImageNet-only, ImageNet with a in-domain decay phase, and in-domain only.}
    \label{fig:in1k_vs_domain_mls}
\end{figure}

\paragraph{From-scratch in-domain distillation suffices.} Previous work~\cite{mannix_preserving_2025} explored continual in-domain distillation after first distilling on ImageNet. We find that at matched compute budgets, in-domain distillation from scratch performs on par with continual distillation (\cref{fig:in1k_vs_domain_mls}). This means that practitioners only interested in one application domain need to handle far less training data (between 7$\times$ and 193$\times$ in our example scenarios) without sacrificing performance. 
If distillation for several domains is required, an ImageNet-distilled base can be used to reduce distillation compute further. For our experiments in \cref{fig:in1k_vs_domain_mls} we spent 59\% of the compute on ImageNet distillation and 41\% on in-domain continual distillation, so sharing an ImageNet base between four domains would reduce total compute to 56\%.
Importantly, this gain only holds if training on multiple domains; for a single domain, training from scratch is equally effective and avoids the need for a large, generic dataset entirely.

\begin{table}
    \nicetable
    \footnotesize
    \centering
    \caption{\textbf{In-domain distillation is robust under domain-typical distribution shifts.} \emph{NABirds \& Herbarium.} We distill on half the dataset and perform probe fitting and evaluation on that half (ID) or the other half (OOD). Splitting is by class based on the taxonomy to induce a distribution shift. \emph{iWildCam.} Distillation and probe fitting are performed on one set of camera trap locations (ID) and evaluation also on a disjunct set of locations (OOD). Results are on DINOv2-S$\rightarrow$Ti.}
    \vspace{-1ex}
    \begin{tabular}{lcccccc}
    \toprule
     & \multicolumn{2}{c}{NABirds} & \multicolumn{2}{c}{Herbarium} & \multicolumn{2}{c}{iWildCam}\\
    \cmidrule(lr){2-3}\cmidrule(lr){4-5}\cmidrule(lr){6-7}
    recipe (trained on) & ID & OOD & ID & OOD & ID & OOD\\
    \midrule
    RAPID (in-dom.) & {79.6} & {78.3} & 64.8 & 63.0 & {47.7} & {33.3} \\ %
    RAPID (IN-1k) & -- & 74.4 & -- & 52.2 & 43.5 & 29.9 \\
    \bottomrule
    \end{tabular}
    
    \label{tab:robustness_mls}
\end{table}

\begin{table*}
\nicetable
\footnotesize
    \centering
    \caption{\textbf{RAPID outperforms Proteus and CosPress at a fraction of the compute}. \emph{Finegr.} is the mean over all the 12 finegrained classification datasets. We mainly use DINOv2-B/S as teachers, but some baselines are distilled from \otherhl{other teachers}: DINOv2-S from DINOv2-g, DeiT from a RegNetY-16GF~\cite{radosavovic_designing_2020}, EVA-02 from EVA-CLIP-g/14. Best results among DINOv2-distilled models are bold. \emph{Metrics.} Pascal VOC, ADE20k: mIoU; VOC07: macro mAP; rest: accuracy. $^*$ADE20k is evaluated at 512\,px resolution, which only DINOv2 has seen during training. $^\dagger$Logit KD distilled through a task head trained on ImageNet labels.}
    \vspace{-1ex}
    \begin{tabular}{clccccc|cccccccccccc}
         & & {EFLOP} & {IN-1k} & {Pascal} & {ADE20k}& {\textbf{Finegr.}} & \rot{CUB} & \rot{Pets} & \rot{Flowers} & \rot{Aircraft} & \rot{Cal101} & \rot{Cars} & \rot{C10} & \rot{C100} & \rot{DTD} & \rot{Food} & \rot{SUN} & \rot{VOC07}\\
         \midrule
 \multirow{6}{*}{\rot{ViT-S$\rightarrow$Ti}} & \oc DeiT-Ti & \oc  & \oc 75.1 & \oc 49.4 & \oc 26.2 & \oc 75.4 & \oc 73.6 & \oc 92.2 & \oc 94.0 & \oc 46.7 & \oc 90.3 & \oc 48.3 & \oc 92.9 & \oc 76.5 & \oc 72.0 & \oc 73.0 & \oc 60.5 & \oc 85.1\\
  & \oc EVA-02-Ti & \oc  & \oc 70.5 & \oc 63.1 & \oc 30.5 & \oc 74.7 & \oc 72.2 & \oc 86.1 & \oc 98.2 & \oc 34.1 & \oc 88.9 & \oc 36.9 & \oc 94.9 & \oc 80.9 & \oc 71.7 & \oc 80.7 & \oc 65.0 & \oc 86.4\\
   & CosPress-Ti & 8.7 & 76.3 & \underline{68.3} & \underline{35.1} & \underline{80.8} & \underline{80.7} & \underline{92.5} & \underline{98.2} & \underline{54.3} & \textbf{92.1} & \underline{62.7} & \underline{94.9} & \underline{81.0} & \underline{75.6} & \underline{81.3} & \underline{67.9} & \underline{88.2}\\
  & Proteus-Ti & 10.6 & 75.9 & 68.1 & 34.2 & 79.8 & 80.2 & 92.1 & 97.9 & 52.8 & \underline{92.0} & 56.5 & \underline{94.9} & 80.9 & 74.9 & 80.9 & 66.4 & 87.6\\
  & Logit KD Ti& 8.6 & \underline{76.7}$^\dagger$ & 52.5 & 29.3 & 78.0 & 76.9 & 92.3 & 96.7 & 51.8 & 90.9 & 55.5 & 94.7 & 79.7 & 72.2 & 75.5 & 62.5 & 87.1\\
 \cmidrule{2-19}
  & RAPID-Ti (Ours) & 1.7 & \textbf{76.8} & \textbf{71.0} & \textbf{36.2} & \textbf{81.5} & \textbf{81.7} & \textbf{93.3} & \textbf{98.4} & \textbf{56.8} & 91.6 & \textbf{63.4} & \textbf{95.0} & \textbf{81.1} & \textbf{76.3} & \textbf{82.5} & \textbf{68.8} & \textbf{88.8}\\
 \midrule
 \midrule
 \multirow{6}{*}{\rot{ViT-B$\rightarrow$S}} & \oc DINOv2-S & \oc & \oc 81.0 & \oc 74.8 & \oc 45.6$^*$ & \oc 87.2 & \oc 86.1 & \oc 94.7 & \oc 99.5 & \oc 70.4 & \oc 94.2 & \oc 78.9 & \oc 97.7 & \oc 87.7 & \oc 80.7 & \oc 89.3 & \oc 75.5 & \oc 91.5\\
  & \oc DeiT & \oc  & \oc 81.0 & \oc 59.3 & \oc 28.0 & \oc 80.6 & \oc 78.4 & \oc 93.9 & \oc 97.1 & \oc 55.0 & \oc 91.5 & \oc 65.5 & \oc 95.5 & \oc 81.5 & \oc 75.6 & \oc 78.5 & \oc 66.4 & \oc 88.6\\
  & \oc EVA-02-S & \oc  & \oc 78.8 & \oc 68.8 & \oc 36.6 & \oc 82.7 & \oc 77.3 & \oc 90.7 & \oc 99.2 & \oc 48.9 & \oc 94.5 & \oc 64.3 & \oc 97.6 & \oc 88.3 & \oc 77.2 & \oc 89.5 & \oc 74.3 & \oc 90.1\\
  & Proteus-S & 39.1 & \underline{81.9} & \underline{75.0} & \underline{41.4} & \underline{85.2} & 83.2 & \textbf{95.2} & \underline{98.9} & \underline{61.8} & \underline{93.0} & 72.4 & \textbf{97.9} & \textbf{87.4} & \textbf{79.9} & \underline{88.4} & \underline{72.9} & \underline{91.7}\\
  & Logit KD S & 31.9 & \underline{81.9}$^\dagger$ & 61.4 & 35.1 & 83.6 & \underline{83.9} & 95.0 & 97.9 & 59.6 & 92.5 & \underline{73.0} & 97.0 & 85.9 & 77.1 & 82.9 & 68.6 & 89.9\\
 \cmidrule{2-19}
  & RAPID-S (Ours) & 8.0 & \textbf{82.3} & \textbf{75.1} & \textbf{41.5} & \textbf{85.9} & \textbf{84.5} & \underline{95.1} & \textbf{99.5} & \textbf{64.6} & \textbf{93.3} & \textbf{74.1} & \underline{97.4} & \underline{86.9} & \underline{79.8} & \textbf{88.8} & \textbf{74.1} & \textbf{92.1}\\
  \bottomrule
    \end{tabular}
    
    \label{tab:general_purpose_mls}
\end{table*}

\paragraph{Distilled features are robust against domain-typical distribution shifts.} Good performance within the target domain is the relevant criterion for applying vision models. However, the data seen during inference often deviates slightly from the distillation data due to distribution shift over time or between use cases. Overfitting to the distillation data would thus be harmful. We evaluate robustness in two settings: iWildCam~\cite{beery_iwildcam_2021} provides in-domain (ID) and out-of-domain (OOD) test sets for species classification from camera traps, with the OOD test set containing unseen camera locations. We train a linear probe on ID train and evaluate on ID test and OOD test. For NABirds~\cite{vanhorn_building_2015} and Herbarium~\cite{tan_herbarium_2019}, we induce a distribution shift by splitting both datasets by class at the highest taxonomy level feasible (NABird: family, Herbarium: genus). We distill on one half of each dataset, and then fit and evaluate the probe on the other half. We report the mean over both permutations and compare to IN-1k distillation. We find little performance drop of in-domain distillation between ID and OOD on NABirds (-1.3) and Herbarium (-1.8). On iWildCam, we see a comparable difference between ID and OOD (-14.4) compared to IN-1k distillation (-13.6), and we achieve both higher ID and OOD scores. See \cref{tab:robustness_mls}.

\subsection{Fast general-purpose distillation}
Our method is not limited to in-domain distillation, but also shows state-of-the-art in general-purpose distillation. RAPID exceeds the performance of Proteus~\cite{zhang_accessing_2025} and CosPress \cite{mannix_preserving_2025} on ImageNet-1k, finegrained classification, and segmentation benchmarks~(\cref{tab:general_purpose_mls}).

\paragraph{Significantly faster convergence than SoTA methods.}
Our method achieves state-of-the-art performance on general-purpose distillation with dramatically reduced training time compared to prior methods. On both ViT-S and ViT-B teachers, our approach converges to the same performance as Proteus and CosPress while requiring only a fraction of the compute. For ViT-S to ViT-Ti distillation on ImageNet-1k, we surpass these models' final performance at just 1.7 EFLOP, a 5.1$\times$ (CosPress) to 6.2$\times$ (Proteus) reduction, see \cref{tab:general_purpose_mls}. For ViT-B to ViT-S distillation, we slightly outperform Proteus with 
$4.9\times$ less compute.

\paragraph{RAPID reaches far higher performance on low compute budgets.} Especially at low compute budgets, our method shows strong performance. 
Even at a compute budget of 0.08 EFLOP (11\,h on a MacBook Pro M4), RAPID already achieves 72.4 per cent on ImageNet-1k and 76.6 on mean finegrained performance, while Proteus achieves only 48.2 (IN-1k) and 56.9 (mean finegrained), respectively (\cref{fig:compute_grid_mls}). This pattern is consistent across datasets and evaluations.

\subsection{Further analyses}

\paragraph{Optimal teacher size depends on the distillation dataset.}
The optimal teacher size for distillation is not universal, but depends on the target dataset. Consistent with earlier work~\cite{zhang_accessing_2025}, we find that for distilling a ViT-Ti student on ImageNet-1k, a ViT-S teacher yields the best performance, while larger teachers (e.g., ViT-B) degrade the performance (\cref{tab:teachers_larger_id}, top). However, on in-domain datasets, the student benefits from a larger teacher~(\cref{tab:teachers_larger_id}, bottom).
We hypothesize that this behavior stems from differences in data complexity: on diverse datasets like ImageNet-1k, the teacher’s features span a high-dimensional space. A ViT-Ti student lacks the capacity to fully capture this complexity, degrading performance when distilling from a larger teacher. On narrow domains, where data lies on a lower-dimensional manifold, the relevant features are simpler and more structured. 
Here, a larger teacher provides more discriminative signals that the ViT-Ti student can effectively distill, allowing it to learn a compact and high-quality representation.

\paragraph{Similar effects across diverse teacher architectures.}
RAPID generalizes across vision foundation models with different training objectives.
We achieve good performance in both general-purpose and in-domain distillation when applying our recipe to CLIP (weakly supervised via contrastive text-image learning), C-RADIOv3 (an agglomerative model trained on multiple sources), and DINOv3 (purely self-supervised), see \cref{tab:teachers_other_id}. In-domain distillation from scratch matches teacher performance on CLIP and C-RADIOv3, confirming the trends observed with DINOv2. On DINOv3, our ViT-S matches the performance of DINOv3-S distilled on LVD-1689M. This shows that our recipe is broadly applicable across modern foundation models and not tied to a specific model or training paradigm.

\begin{figure}
    \centering
    \includegraphics[width=\linewidth]{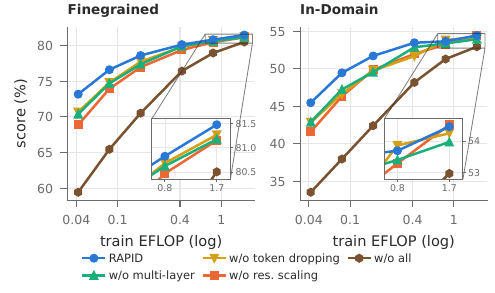}
    \vspace{-4ex}
    \caption{\textbf{All our components contribute, especially for low compute budgets.} DINOv2-S$\rightarrow$Ti distilled on ImageNet-1k. \emph{In-Domain:} mean over the eight in-domain evaluations.}
    \label{fig:ablations_mls}
\end{figure}

\paragraph{Ablations and convergence speed.} We ablate token dropping, resolution scaling, and multi-layer supervision in a compute-matched setting on ViT-S$\rightarrow$Ti distillation. We find that all components significantly improve performance on low compute budgets, even though the gap narrows at higher compute budgets (\cref{fig:ablations_mls}). 

We also test adding components introduced by CosPress and Proteus to RAPID and find that they do not improve over our recipe, see \cref{tab:ablations_loss}. Lastly, we do not find a significant difference between L2 and cosine loss. 

\begin{table}
\nicetable
\footnotesize
\setlength{\tabcolsep}{2pt}
    \centering
    \caption{\textbf{Additional components do not improve our recipe.} DINOv2 ViT-S$\rightarrow$-Ti, distilled on ImageNet-1k, rows are step-matched (Proteus loss: 2, rest: 1.7\,EFLOP). \emph{L2 loss}: L2 instead of the cosine loss. \emph{CosPress heads}:  CosPress' heads~\cite{mannix_preserving_2025} instead of our projections. \emph{Proteus mask term}: Proteus' masked-patch loss~\cite{zhang_accessing_2025} added to RAPID. \emph{In-domain}: mean over the eight in-domain evaluations.}
    \begin{tabular}{lccccc}
    \toprule
        & {Finegr.} & {IN1k} & {Pascal} & {ADE20k} & {In-dom.} \\
        \midrule
        RAPID & \textbf{81.5} & 76.8 & \textbf{71.0} & \textbf{36.2} & \textbf{54.5} \\ %
        \; w/ L2 loss & 81.2 & 76.8 & 70.9 & 35.2 & 54.4 \\ %
        \; w/ CosPress heads & 81.4 & \textbf{76.9} & 67.6 & 35.9 & 53.8 \\ %
        \; w/ Proteus mask term & 80.6 & 76.5 & 70.0 & 35.7 & 53.8 \\ %
    \bottomrule
    \end{tabular}
    
    \label{tab:ablations_loss}
\end{table}

\begin{table}
\nicetable
\footnotesize
\setlength{\tabcolsep}{2pt}
    \centering
    \caption{\textbf{\otherhl{Larger teachers} help in-domain, but not general-purpose, distillation.} \emph{Top.} Distillation from DINOv2-S consistently outperforms distillation from DINOv2-B on ImageNet. \emph{Bottom.} In-domain distillation profits more from using the larger teacher as compute grows. Student is always ViT-Ti.}
    \begin{tabular}{lc|cccccccccc}
    \toprule
        \multicolumn{2}{r}{}  & \multicolumn{2}{c}{Finegr.} & \multicolumn{2}{c}{Herbarium} & \multicolumn{2}{c}{NABirds} & \multicolumn{2}{c}{iWC OOD} & \multicolumn{2}{c}{Aircraft} \\
        \cmidrule(lr){3-4}\cmidrule(lr){5-6}\cmidrule(lr){7-8}\cmidrule(lr){9-10}\cmidrule(lr){11-12}
        \multicolumn{2}{r|}{Teacher} & S & \oc B & S & \oc B & S & \oc B & S & \oc B & S & \oc B \\
        \midrule
        \multicolumn{12}{c}{\emph{distillation on IN-1k}} \\
        \multirow{3}{*}{\rot{EFLOP}} & 0.8 & \textbf{80.8} & \oc 74.9 & \textbf{46.7} & \oc 39.3 & \textbf{72.7} & \oc 61.2 & \textbf{28.3} & \oc 24.4 & \textbf{55.8} & \oc 42.5 \\
         & 1.7 & \textbf{81.5} & \oc 76.1 & \textbf{48.5} & \oc 39.9 & \textbf{73.0} & \oc 62.3 & \textbf{29.9} & \oc 23.5 & \textbf{56.8} & \oc 44.2 \\
         & 4.0 & \textbf{81.7} & \oc 77.5 & \textbf{48.2} & \oc 39.2 & \textbf{73.1} & \oc 64.7 & \textbf{29.4} & \oc 25.8 & \textbf{56.4} & \oc 47.4 \\
        \midrule
        \multicolumn{12}{c}{\emph{in-domain distillation}} \\
        \multirow{3}{*}{\rot{EFLOP}} & 0.4 & -- & \oc -- & 61.9 & \oc \textbf{64.7} & \textbf{79.0} & \oc 78.7 & 33.3 & \oc \textbf{34.7} & 72.1 & \oc \textbf{72.5} \\
         & 0.8 & -- & \oc -- & 61.9 & \oc \textbf{65.6} & 79.3 & \oc \textbf{80.0} & 32.4 & \oc \textbf{33.8} & 71.8 & \oc \textbf{73.3} \\
         & 1.6 & -- & \oc -- & 61.6 & \oc \textbf{65.8} & 79.2 & \oc \textbf{80.9} & \textbf{34.0} & \oc 33.6 & 71.4 & \oc \textbf{73.1} \\
    \bottomrule
    \end{tabular}
    
    \label{tab:teachers_larger_id}
\end{table}

\begin{table}
\nicetable
\footnotesize
\setlength{\tabcolsep}{2pt}
    \centering
    \caption{\textbf{Our recipe generalizes across \teacherhl{teacher}  families.} All models use patch size 16, resolution 256px (CLIP: 224px). $^*$ADE20k is evaluated at 512\,px resolution, which only DINOv2, DINOv3 and C-RADIOv3 teachers have seen during training. \emph{In-domain:} mean over the eight in-domain evaluations.}
    \label{tab:teachers_other_id}
    \begin{tabular}{clc|cccc|cccc|c}
    \toprule
         &  & \rot{EFLOP} & \rot{IN1k} & \rot{Pascal} & \rot{ADE20k} & \rot{Finegr.} & \rot{Herbarium} & \rot{NABirds} & \rot{iWC OOD} & \rot{Aircraft} & \rot{In-dom.} \\
        \midrule
        \multirow{9}{*}{\rot{ViT-B$\rightarrow$S}} & \multicolumn{2}{l}{\tc CLIP} & \tc 80.6 & \tc 67.9 & \tc 38.8 & \tc 86.4 & \tc 53.9 & \tc 69.6 & \tc 28.3 & \tc 59.9 & \tc 55.2 \\ %
         & \; IN-1k & 8.0 & 78.4 & 69.5 & 36.8 & 82.2 & 51.4 & 65.8 & 25.2 & 49.5 & 52.2 \\ %
         & \; in-dom. & 1.6 & -- & -- & -- & -- & 58.9 & 68.6 & 27.6 & 61.9 & 56.2 \\ %
         & \multicolumn{2}{l}{\tc C-RADIOv3} & \tc 82.5 & \tc 80.0 & \tc 50.1$^*$ & \tc 88.5 & \tc 68.2 & \tc 72.3 & \tc 30.7 & \tc 63.3 & \tc 59.6 \\ %
         & \; IN-1k & 8.0 & 80.6 & 76.5 & 42.9 & 84.5 & 54.8 & 68.6 & 28.6 & 56.5 & 55.1 \\ %
         & \; in-dom. & 1.6 & -- & -- & -- & -- & 67.7 & 72.2 & 30.3 & 64.1 & 59.8 \\ %
         & \multicolumn{2}{l}{\tc DINOv3} & \tc 84.8 & \tc 81.8 & \tc 51.1$^*$ & \tc 91.5 & \tc 72.8 & \tc 87.2 & \tc 38.3 & \tc 84.5 & \tc 68.6 \\ %
         & \; IN-1k & 8.0 & \textbf{82.6} & \textbf{79.4} & \textbf{44.0} & \textbf{88.8} & \textbf{62.6} & \textbf{84.1} & \textbf{32.9} & \textbf{75.9} & \textbf{64.2} \\ %
         & \; in-dom. & 1.6 & -- & -- & -- & -- & \textbf{72.2} & \textbf{85.1} & \textbf{34.4} & \textbf{84.2} & \textbf{67.6} \\ %
        \midrule
        \multirow{3}{*}{\rot{S$\rightarrow$Ti}} & \multicolumn{2}{l}{\tc DINOv3} & \tc 80.4 & \tc 77.9 & \tc 45.9$^*$ & \tc 88.8 & \tc 64.4 & \tc 80.2 & \tc 31.8 & \tc 77.9 & \tc 63.1 \\ %
         & \; IN-1k & 1.6 & 76.4 & 70.6 & 37.8 & 83.5 & 55.1 & 73.1 & 26.5 & 63.6 & 56.8 \\ %
         & \; in-dom. & 0.4 & -- & -- & -- & -- & 65.7 & 77.5 & 27.7 & 76.6 & 62.0 \\ %
    \bottomrule
    \end{tabular}
    
\end{table}

\section{Conclusion}
\label{sec:conclusion}

We present a simple distillation recipe, RAPID, that drastically reduces training compute while setting new state-of-the-art results on a variety of datasets. 
By combining multi-layer distillation, token dropping and progressive resolution scaling, our approach to in-domain distillation outperforms same-size distilled models trained on web-scale data on in-domain evaluation and almost matches the performance of $4\times$ larger teacher foundation models. 
Our models are distilled from scratch on in-domain datasets on as few as 7,000 samples and demonstrate that efficient domain-specific models can be built without relying on generic pretraining or large compute budgets. 
Our work makes in-domain distillation practical and accessible for real-world applications by reducing distillation cost significantly compared to the existing methods.
Looking ahead, we believe that this opens the door to further advances in feature-based distillation and allows for lightweight high-performance models even in data-scarce domains.

\paragraph{Limitations.} 
Token dropping requires a non-hierarchical ViT, so our recipe does not transfer directly to models with convolutional or hierarchical components. In-domain distillation produces one student per domain, and its cost pays off only when inference volume is high enough. We did not evaluate domains far from the teacher's training data, such as medical or remote-sensing imagery. Finally, we evaluate frozen features with linear probes to isolate feature quality. With larger task heads, the gap between student and teacher may differ.

\section*{Acknowledgments}
The project was funded by the Deutsche Forschungsgemeinschaft (DFG, German Research Foundation) – Project-ID 454648639 – SFB 1528. The authors gratefully acknowledge the computing time granted by the Resource Allocation Board and provided on the supercomputer Emmy/Grete at NHR-Nord@G\"ottingen as part of the NHR infrastructure. The calculations for this research were conducted with computing resources under the project nib00021.

{
    \small
    \bibliographystyle{ieeenat_fullname}
    \bibliography{main}
}

\end{document}